\documentclass[letterpaper]{article} 
\usepackage{aaai2026}  
\usepackage{times}  
\usepackage{helvet}  
\usepackage{courier}  
\usepackage[hyphens]{url}  
\usepackage{graphicx} 
\usepackage{natbib}  
\usepackage{caption} 
\usepackage{amsmath}
\usepackage{amssymb}
\usepackage{amsthm}
\usepackage{booktabs}
\usepackage{algorithm}
\usepackage{algorithmic}

\ifdefined
\fi

\title{ReScope-H: Breakpoint-Driven Minimal-Disruption Plan Repair for\\Heterogeneous Multi-Robot Collaboration}
\author{
    Qinglin Li,
    Xianqiang Zhu\thanks{Corresponding author: \texttt{zhuxianqiang@nudt.edu.cn}.},
    Xueqin Huang,
    Yuechao Zang,\\
    Cheng Zhu,
    Sheng Zhang,
    Qiangzhen Zhang
}
\affiliations{
    National Key Laboratory of Information Systems Engineering,\\
    National University of Defense Technology, Changsha, China
}
\nocopyright

\begin{document}

\maketitle

\begin{abstract}
Heterogeneous multi-robot teams frequently fail during long-horizon execution when local physical disturbances, such as partially closed doors, blocked single-lane corridors, or posture-dependent clearance violations, break nominal plan preconditions. Static symbolic planners ignore how doorway geometry and arm posture jointly govern traversability, whereas unconstrained LLM planners lack explicit impact boundaries and often resort to costly global replanning or prolonged trial-and-error after minor faults. We present \textbf{ReScope-H}, a breakpoint-driven plan repair framework that separates deterministic impact bounding from bounded LLM patch generation. ReScope-H couples symbolic preconditions with posture-dependent geometric feasibility and distinguishes confirmed failures from unverified states through bounded active observation. Once a breakpoint is confirmed, it uses the plan dependency graph to bound the causal side effects of both the failure and candidate patches, escalating from local recovery to global replanning under an independent verifier that enforces symbolic soundness, geometric feasibility, and preservation of unaffected commitments. Evaluated across 3 buildings, 4 heterogeneous robots, and 82 long-horizon tasks spanning 902 closed-loop physics episodes, ReScope-H reaches 67.2\% success on single-breakpoint tasks and achieves the highest overall success at 57.3\%, significantly outperforming classical STRIPS replanning, global-replanning, and open-loop baselines while matching or exceeding reactive LLM baselines with 2.9 to 6.0 times fewer LLM calls and a 3.3-fold reduction in step-normalized physical violations.
\end{abstract}

\section{Introduction}

Heterogeneous robot teams pair aerial drones, compact ground robots, and wheeled bimanual manipulators to handle long-horizon inspection and transport across indoor-outdoor buildings. Real physical execution rarely matches an offline plan. A hinged door left partly shut, a teammate occupying a single-lane corridor, a wide carrying posture, an in-transit object drop, or a target shifted out of reach can invalidate nominal preconditions mid-run. Each violation creates a \textbf{task breakpoint} that blocks dependent actions across the team.

Existing coordination methods struggle when discrete causal dependencies couple tightly with continuous geometry. Classical multi-robot planners and static schedulers model robots with fixed footprints and fully observable boolean states. They miss local physical fixes, such as a humanoid tucking its arms to pass a narrow doorway instead of replanning the whole team. Hierarchical 3D scene graphs \citep{hughes2022hydra,gu2024conceptgraphs} capture rich geometry and semantics, but they do not track how a local physical disturbance propagates across cross-robot commitments. Passing raw full-scene geometry straight into a language model also inflates prompt size and triggers spatial errors. Meanwhile, online LLM planners such as ReAct, SMART-LLM, EmboTeam, and COHERENT lack explicit impact boundaries and uncertainty-aware monitoring. Small local faults or brief occlusions therefore trigger global replanning or long trial-and-error loops, breaking unaffected commitments while raising token cost and collision risk.

\begin{figure*}[t]
\centering
\includegraphics[width=0.86\textwidth]{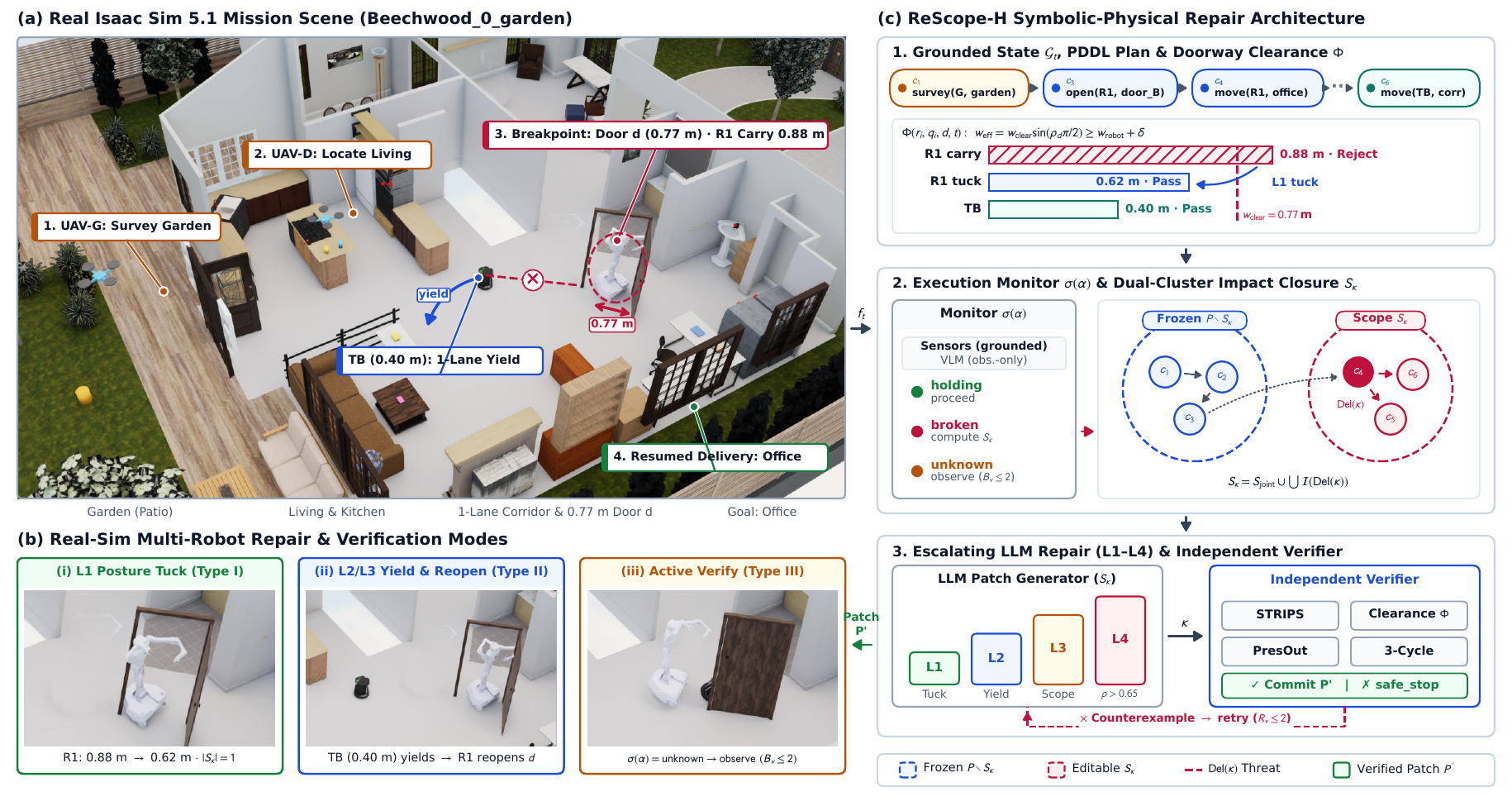}
\caption{Overview of ReScope-H. (a) Four-robot heterogeneous mission scene featuring aerial survey, corridor yielding, and a narrow-doorway breakpoint. (b) Representative recovery actions: posture tucking (L1), teammate yielding and door reopening (L2/L3), and active verification (Type III). (c) Symbolic-physical repair pipeline coupling clearance grounding $\Phi$, impact closure $S_\kappa$, and verified L1--L4 escalation.}
\label{fig:overview}
\end{figure*}

We address these gaps with \textbf{ReScope-H}, a breakpoint-driven plan repair framework that separates deterministic impact bounding from bounded LLM patch generation (Figure~\ref{fig:overview}). Instead of using an LLM as an unconstrained global replanner, ReScope-H relies on a grounded planning state and dependency closures to identify \emph{which preconditions are refuted}, \emph{how far each candidate's side effects spread}, and \emph{which external commitments stay frozen}. Within that verified scope, the LLM proposes structured local repairs using on-demand local spatial context.

Our main contributions are threefold:
\begin{itemize}
    \item \textbf{Breakpoint-Driven Plan Repair.} We present \textbf{ReScope-H}, separating deterministic impact bounding from bounded LLM patch synthesis to escalate from local recovery to global replanning while freezing unaffected commitments.
    \item \textbf{Physical Feasibility and Verified Repair.} We couple posture-dependent doorway traversability $\Phi$ and three-valued execution monitoring with symbolic side-effect closures and an independent verifier guaranteeing finite-step termination.
    \item \textbf{Multi-Robot Breakpoint Benchmark.} We evaluate 82 tasks across three buildings and four heterogeneous robots in 902 sensor-grounded OmniGibson / Isaac Sim 5.1 episodes, validating locality, efficiency, step-normalized safety, and success gains.
\end{itemize}

\section{Related Work}

\subsection{Language Models for Heterogeneous Multi-Robot Collaboration}

Early work grounded LLMs in single-agent affordances, multimodal feedback, and spatial value maps \citep{ahn2022saycan,driess2023palme,huang2023innermonologue,huang2023voxposer,yao2023react}. Multi-robot extensions fall into two groups. Offline methods such as SMART-LLM, LaMMA-P, DART-LLM, LiP-LLM, and PIP-LLM combine LLMs with PDDL solvers, dependency graphs, or integer programming for initial allocation \citep{kannan2024smartllm,zhang2025lammap,wang2024dartllm,obata2025lipllm,shi2025pipllm}, typically regenerating the full plan on failure. Online systems such as RoCo, COHERENT, CoMuRoS, EmboTeam, and LLM-HBT coordinate teams via dialogue, oracle-executor loops, centralized replanning, or behavior-tree extension \citep{mandi2024roco,liu2024coherent,borate2025comuros,emboteam2026,wang2025llmhbt}. ReScope-H differs by bounding how far a fault and each repair candidate may alter cross-robot commitments, enforcing external commitment preservation through an independent verifier.

\subsection{Scene Graphs and Multimodal Perception}

Hierarchical and task-driven 3D scene graphs \citep{hughes2022hydra,gu2024conceptgraphs,maggio2024clio} and scene-graph planners \citep{rana2023sayplan,strader2025mr3dsg} provide structured spatial memory, while HGWM separates prior hypotheses from verified truth via \texttt{predict-then-ground} \citep{hgwm2026}. We adopt $\texttt{prior} \neq \texttt{grounded}$ inside runtime monitoring so stale beliefs trigger bounded observation rather than repair. End-to-end VLA policies and latent world models excel at short-horizon control \citep{black2025pi0,contactguard2026} but lack cross-robot causal checks or zero-shot local plan repair; ReScope-H keeps visual models non-authoritative.

\subsection{Plan Repair and Execution Monitoring}

Classical plan repair shows that local patching is not always cheaper than replanning from scratch under widespread collapse \citep{nebel1995planrepair}. Building on plan stability and multi-agent repair \citep{fox2006planstability,komenda2012mapr}, ReScope-H couples causal-link impact bounding with continuous clearance $\Phi$, an impact-ratio threshold, and post-hoc verification. Under partial observability \citep{kaelbling2013tamp,garrett2021tamp}, it separates confirmed faults from unverified states and caps active observation to prevent false alarms and livelocks.

\section{Problem Formulation}

\subsection{Physical-Symbolic State and Geometric Feasibility}

Let $\mathcal{R} = \{r_1, \dots, r_n\}$ be a heterogeneous multi-robot team operating in a multi-room building. We represent the grounded planning state at time $t$ as a four-tuple linking continuous geometry to discrete task causality:
\begin{equation}
\mathcal{G}_t = \langle \mathcal{S}_t,\ \mathcal{A}_t,\ \mathcal{T}_t,\ \Phi \rangle.
\end{equation}

The spatial layer $\mathcal{S}_t$ stores rooms, articulated passages, and manipulable objects. Each hinged door $d$ has a measured clear width $w_{\text{clear}}(d)$, opening ratio $\rho_d(t) \in [0, 1]$, and leaf sweep volume, while each object records grounded pose, grasp status, and base-relative reachability. Every state variable carries a provenance tag $\mathrm{src}(v) \in \{\texttt{prior},\ \texttt{grounded},\ \texttt{stale}\}$ and timestamp $\tau$.

The platform layer $\mathcal{A}_t$ records each robot's skill set $\mathrm{cap}(r_i)$ and posture-dependent lateral width $w_{\text{robot}}(r_i, q_i)$. In our team, the wheeled ground robot is $0.40\,\text{m}$ wide and the indoor quadrotor is $0.42\,\text{m}$ wide. The bimanual humanoid spans $0.62\,\text{m}$ in tucked navigation posture, $0.88\,\text{m}$ in single-arm carrying posture, and $1.04\,\text{m}$ with extended arms. Changing configuration $q_i$ lets a robot shrink its lateral footprint actively.

The task layer $\mathcal{T}_t$ holds a validated sequential semantic plan $P = \langle a_1, \dots, a_m \rangle$ and its static dependency graph $D_P = (V, E)$. Using STRIPS notation \citep{fikes1971strips}, each action $a_i$ specifies preconditions $\mathrm{pre}(a_i)$, add effects $\mathrm{add}(a_i)$, and delete effects $\mathrm{del}(a_i)$. Each step forms a \textbf{commitment} $c_i = \langle \text{skill}, \text{robot}, \text{support}, \text{order}, \text{resource} \rangle$, and $\mathcal{L}$ collects all preconditions, resource bindings, and ordering constraints across commitments.

The geometric feasibility constraint $\Phi(r_i, q_i, d, t)$ binds symbolic traversal preconditions to doorway geometry and robot posture. Robot $r_i$ in configuration $q_i$ passes the simulator feasibility check for door $d$ at time $t$ when:
\begin{equation}
\begin{aligned}
w_{\text{eff}}(d, t) &= w_{\text{clear}}(d) \cdot \sin\!\left(\rho_d(t)\tfrac{\pi}{2}\right) \\
&\ge w_{\text{robot}}(r_i, q_i) + \delta_{\text{safe}},
\end{aligned}
\label{eq:phi}
\end{equation}
where $\delta_{\text{safe}} = 0.06\,\text{m}$ provides $3\,\text{cm}$ of lateral margin per side. Here $w_{\text{eff}}(d, t)$ serves as a smooth simulator-aligned angled-chord proxy bounded by $2w_{\text{clear}}\sin(\theta/2)$; it is exact at $\rho_d \in \{0, 1\}$, though looser than straight-through projection $w_{\text{clear}}(1-\cos\theta)$ at partial angles. We measure $w_{\text{clear}}(d)$ from the projected intersection of the doorframe and the opened leaf to account for double doors and assembly offsets. This inequality separates four physical regimes: direct passage under the current posture, passage after switching to a narrower posture $q'_i$, blockage by a closed or under-opened leaf, and permanent platform incompatibility. For instance, a $0.53\,\text{m}$ office door admits the $0.40\,\text{m}$ ground robot but never the $0.62\,\text{m}$ humanoid, even when fully open. We also classify corridor capacity from the 2D Euclidean Distance Transform (EDT) throat width, marking any passage narrower than two robot widths plus passing clearance as a single-lane bottleneck.

\subsection{Breakpoint-Driven Plan Repair Problem}

Physical disturbances and partial observability can invalidate preconditions in $\mathcal{L}$ at runtime. Let $C_u$ denote the set of unexecuted commitments in the remaining suffix $P_t$. A \textbf{task breakpoint} occurs when grounded feedback refutes any dependency $\alpha \in \mathcal{L}$ required by $c \in C_u$. Such faults include doorway or corridor blockages, in-transit object drops that break \texttt{holding} and leave object pose \texttt{unknown}, and shifted targets that break \texttt{within\_reach}. We categorize breakpoints into three classes: \textbf{Type I} faults are self-recoverable by one robot, \textbf{Type II} involve cross-robot side effects or corridor interference, and \textbf{Type III} stem from silent or unobserved state drift. Given a confirmed breakpoint at time $t$, plan repair takes $\langle P_t, \mathcal{G}_t, G, f_t \rangle$, where $P_t$ is the unexecuted suffix, $G$ is the goal, and $f_t$ is provenance-bound feedback, while the executed prefix stays fixed.

A valid repaired suffix $P'_t$ must satisfy three requirements: symbolic soundness under the STRIPS action model, continuous geometric feasibility under $\Phi$ and corridor capacities, and goal achievement $G$. Among valid patches, the objective is minimal disruption: keep the intervention level as local as possible and preserve all commitments outside the fault's causal impact scope. If no valid patch exists within finite execution and query budgets, the system must halt safely via \texttt{unknown\_safe\_stop}.

In Figure~\ref{fig:overview}a, drones survey the garden and living room, humanoid R1 (\texttt{humanoid\_0}) opens door B and enters the office, ground robot TB (\texttt{turtlebot\_0}) traverses door B to search the corridor, and R1 searches the office. Mid-run, door B closes before TB passes (Type II) and an interior door becomes stale (Type III).

\section{The ReScope-H Framework}

\begin{figure*}[t]
\centering
\includegraphics[width=0.88\textwidth]{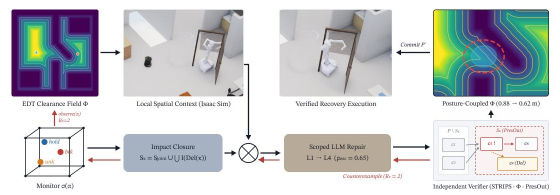}
\caption{Core mechanisms of ReScope-H. Top: 2D EDT clearance field $\Phi$, local spatial context around a narrow doorway, and verified recovery execution. Bottom: three-valued monitoring $\sigma(\alpha)$ with bounded verification, symbolic impact closure $S_\kappa$, scoped L1--L4 repair, and independent verification.}
\label{fig:modules}
\end{figure*}

ReScope-H solves the breakpoint repair problem through four coupled components (Figures~\ref{fig:overview} and~\ref{fig:modules}): plan synthesis and dependency analysis (Section 4.1), execution monitoring and context extraction (Section 4.2), symbolic impact analysis (Section 4.3), and scoped plan repair and verification (Section 4.4). The semantic planning layer stays strictly separate from low-level physical controllers.

\subsection{Plan Synthesis and Dependency Analysis}

Initial planning translates natural-language tasks into PDDL, solves a sequential plan $P_0$, and validates it before dispatch. Our goal is not to replace classical symbolic planners on fully discrete PDDL domains, but to endow LLM-driven multi-robot pipelines with deterministic impact boundaries, continuous clearance grounding, and verifiable commitment preservation.

Before execution, the plan analyzer builds a forward-directed dependency graph $D_P = (V, E)$ over $P$. Here $V$ contains commitments $c_j$ and step-indexed precondition instances $(\alpha, j)$, including initial-state preconditions, while $E = E_{\mathrm{sup}} \cup E_{\mathrm{thr}} \cup E_{\mathrm{ord}} \cup E_{\mathrm{res}}$. Every precondition instance $(\alpha, j)$ connects forward to $c_j$. A causal support edge $c_i \to (\alpha, j) \in E_{\mathrm{sup}}$ exists iff $\alpha \in \mathrm{add}(a_i) \cap \mathrm{pre}(a_j)$ with $i < j$ and no intervening deleter. Explicit inter-robot ordering constraints $E_{\mathrm{ord}}$, excluding arbitrary sequential linearization, and consecutive shared-platform resource links $E_{\mathrm{res}}$ run strictly forward with $i < j$. A deletion threat $c_k \to (\alpha, j) \in E_{\mathrm{thr}}$ flags an active causal-link clobberer where $\alpha \in \mathrm{del}(a_k)$ with $k < j$ and no intervening producer before $a_j$.

The analyzer defines the forward relation $R$ over $V$ from precondition-to-commitment links and $E_{\mathrm{sup}} \cup E_{\mathrm{ord}} \cup E_{\mathrm{res}}$, while $E_{\mathrm{thr}}$ is used during repair to detect candidate-introduced threats. It precomputes the static failure-impact relation $\mathcal{I}(\alpha, j)$ via the transitive closure $R^{+}$:
\begin{equation}
\mathcal{I}(\alpha, j) = \{\, c \in C_u \mid ((\alpha, j), c) \in R^{+} \,\},
\end{equation}
written $\mathcal{I}(\alpha)$ when the active causal interval is unambiguous. With single-pass fluent tracking under bounded preconditions and effects per action schema, graph construction runs in $O(|P|^2)$ time and closure precomputation in $O(|\mathcal{L}| \cdot (|V| + |E|))$ time, giving $O(1)$ per-condition lookup and $O(|P|)$ set union online.

\subsection{Execution Monitoring and Context Extraction}

ReScope-H uses a two-level spatial abstraction to keep prompt size bounded in large buildings. Nominal execution maintains only coarse room-door topology and symbolic state. When a breakpoint is confirmed, the system extracts a compact \textbf{local spatial context} around the fault, reporting measured doorway clearance $w_{\text{clear}}(d)$, EDT bottleneck capacity, teammate occupancy, local yielding space, and adjacent swap edges.

Runtime feedback $f_t$ is bound to a specific action instance, plan version, and sensor provenance. To prevent visual hallucinations when multimodal perception is attached, ReScope-H defines a non-authoritative \texttt{observation\_only} interface: a VLM may output candidate observations and uncertainty estimates, but authoritative verdicts come only from provenance-bound physical sensors, including joint angles, contact forces, clearance maps, and verified segmentation.

Let $f^{*}$ be the latest state-estimate record for $\alpha \in \mathcal{L}$ at timestamp $\tau^{*}$ in plan version $v$, with provenance $\mathrm{src} \in \{\texttt{prior}, \texttt{grounded}, \texttt{stale}\}$. Let $\mathrm{obs}_t(\alpha)$ hold within sensor visibility and freshness timeout over $[\tau^{*}, t]$, and let $\mathrm{conf}(\tau^{*})$ flag concurrent disagreement among grounded physical sensors at $\tau^{*}$. Non-authoritative VLMs never override a consistent grounded sensor. Writing \texttt{gnd} for \texttt{grounded}, the monitor assigns $\sigma(\alpha) \in \{\text{holding},\ \text{broken},\ \text{unknown}\}$:
{\scriptsize
\begin{equation}
\sigma(\alpha) = \begin{cases}
\text{broken}, & f^{*} \models \neg\alpha \wedge \mathrm{src}{=}\texttt{gnd} \wedge \neg\mathrm{conf}(\tau^{*}) \\
\text{holding}, & f^{*} \models \alpha \wedge \mathrm{src}{=}\texttt{gnd} \wedge \mathrm{obs}_t(\alpha) \wedge \neg\mathrm{conf}(\tau^{*}) \\
\text{unknown}, & \text{otherwise (prior/stale/conflict)}
\end{cases}
\end{equation}}
Two rules govern this monitor. A confirmed grounded refutation latches as \texttt{broken} until a repair action re-establishes $\alpha$, whereas \texttt{holding} requires continuous observability $\mathrm{obs}_t(\alpha)$. Missing, unverified, stale-support, occluded, or concurrently conflicting evidence returns \texttt{unknown} rather than \texttt{broken}.

For the next commitment $c \in C_u$ with dependency $\alpha \in \mathcal{L}$, a \texttt{broken} verdict triggers repair, whereas \texttt{unknown} pauses repair and inserts a low-cost check such as \texttt{observe} or base reorientation. Consecutive checks per condition are capped at $B_{\text{verify}} = 2$ to prevent occlusion livelocks \citep{kaelbling2013tamp}, falling back to \texttt{broken} if $\alpha$ remains \texttt{unknown}. Thus, when an unobserved interior door becomes stale in our running scenario, the monitor inserts \texttt{observe} instead of invoking unnecessary repair.

\subsection{Symbolic Impact Analysis}

When physical feedback refutes one or more dependency conditions $F_{\text{refuted}} \subseteq \mathcal{L}$ on commitment $c_a$, ReScope-H computes two deterministic closures over $D_P$. First, let $\mathcal{I}_{\text{failed}}$ be the $R^{+}$-reachable downstream dependents of $c_a$ over $E_{\mathrm{sup}} \cup E_{\mathrm{ord}} \cup E_{\mathrm{res}}$; the \textbf{joint static breakpoint closure} includes $c_a$ and all downstream dependents over suffix $P$:
\begin{equation}
S_{\text{joint}} = \{c_a\} \cup \mathcal{I}_{\text{failed}} \cup \bigcup_{\alpha \in F_{\text{refuted}}} \mathcal{I}(\alpha).
\end{equation}
Second, any recovery candidate $\kappa \in K_t$ proposed by the LLM can delete or remove preconditions needed by other commitments. Let $\mathrm{Del}(\kappa)$ be the set of threatened step-indexed precondition instances $(\alpha', j)$ deleted by added actions of $\kappa$ without an intervening re-producer, or lost through removed or reordered producer commitments, extracted deterministically from the STRIPS action model so all candidate-induced deletions are formally accounted for in $S_\kappa$ and penalized during ranking. Candidate $\kappa$'s \textbf{full impact scope} is:
\begin{equation}
S_\kappa = S_{\text{joint}} \cup \bigcup_{(\alpha', j) \in \mathrm{Del}(\kappa)} \mathcal{I}(\alpha', j).
\label{eq:skappa}
\end{equation}
In our running scenario, when door B closes before TB passes, $S_{\text{joint}}$ covers TB's transit and corridor search. If the LLM proposes recalling R1 to reopen door B, symbolic extraction detects that moving R1 deletes \texttt{R1\_in\_office}, pulling R1's downstream office search automatically into $S_\kappa$. Downstream cross-robot commitments stay formally accounted for even if the LLM omits side effects.

\begin{algorithm}[t!]
\caption{ReScope-H Breakpoint-Driven Repair Loop}
\label{alg:hetcore}
\scriptsize
\raggedright
\begin{algorithmic}[1]
\REQUIRE $P_0, \mathcal{G}_0, G, \Phi$; $(T_{\max}, K_{\max}, B_{\text{v}}{=}2, R_{\text{v}}{=}2, \rho_{\text{esc}}{=}0.65)$
\ENSURE Status $\in \{\text{success}, \text{unknown\_safe\_stop}\}$ and audit log
\STATE $P \leftarrow P_0$; $(\mathcal{L}, \mathcal{I}) \leftarrow \text{PlanAnalysis}(P)$; $M \leftarrow \mathcal{G}_0$; $\text{steps}, n_{\text{bp}} \leftarrow 0$; $\text{stag}, \text{vcnt} \leftarrow \{\}$; $\text{forb} \leftarrow \emptyset$
\WHILE{$P \neq \emptyset$ \AND $\text{steps} < T_{\max}$}
    \STATE \textbf{if} $\text{Goal}(M)$ \textbf{then return} \texttt{success}
    \STATE $a \leftarrow \text{head}(P)$; $U \leftarrow \text{ordered}\{\alpha \in \mathrm{pre}(a) \mid M.\text{judge}(\alpha){=}\texttt{unknown}\}$
    \STATE \textbf{if} $U \neq \emptyset \wedge \text{vcnt}[U_0] < B_{\text{v}}$ \textbf{then} execute \texttt{observe}$(U_0)$; $\text{steps}\mathrel{+}=1$; update $M$; $\text{vcnt}[U_0]\mathrel{+}=1$; \textbf{continue}
    \STATE \textbf{if} $U \neq \emptyset$ \textbf{then} $M.\text{set}(U_0, \texttt{broken})$ \COMMENT{bounded fallback}
    \STATE $B \leftarrow \{\alpha \in \mathrm{pre}(a) \mid M.\text{judge}(\alpha){=}\texttt{broken}\}$
    \IF{$B = \emptyset$}
        \STATE execute $a$; $\text{steps}\mathrel{+}=1$; collect $f, \text{LocalCtx}$; update $M$
        \STATE \textbf{if} $a.\text{success}$ \textbf{then} (\textbf{if} nominal: $\text{stag}\leftarrow\{\}$, $\text{forb}\leftarrow\emptyset$); $P \leftarrow \text{tail}(P)$; \textbf{continue}
        \STATE \textbf{if} $a$ is recovery \textbf{then} $\text{forb} \leftarrow \text{forb} \cup \{a\}$
    \ELSE
        \STATE extract $f$ from $B$ and $\text{LocalCtx}$ around $a$
    \ENDIF
    \STATE $\text{bp} \leftarrow \text{active\_nominal}(P)$; $\text{stag}[\text{bp}]\mathrel{+}=1$; $n_{\text{bp}}\mathrel{+}=1$
    \STATE \textbf{if} $n_{\text{bp}} > K_{\max}$ \textbf{then return} \texttt{unknown\_safe\_stop}
    \STATE compute $S_{\text{joint}}$ and $r_{\text{imp}} = |S_{\text{joint}}| / |P|$
    \STATE $\text{fb}_{L4} \leftarrow (S_{\text{joint}}{=}P) \vee (|P|{\ge}4 \wedge (|\mathcal{R}_{\text{aff}}|{\ge}2 \vee |F_{\text{refuted}}|{\ge}2) \wedge r_{\text{imp}} > \rho_{\text{esc}})$
    \STATE $\text{min\_lvl} \leftarrow 4$ if $\text{fb}_{L4}$ else ($2$ if $\text{cross\_block} \vee \text{stag}[\text{bp}]{\ge}2$ else $1$); $\text{v\_fb} \leftarrow []$; $\text{ok} \leftarrow \text{false}$
    \FOR{$\text{retry} = 1$ \TO $R_{\text{v}}$ \textbf{while} $\neg\text{ok}$}
        \STATE $K_t \leftarrow \text{LLMPropose}(f, P, \text{LocalCtx}, \text{min\_lvl}, \text{forb}, \Phi, \text{v\_fb})$
        \STATE extract $S_\kappa$ ($S_\kappa{=}P$ iff L4); filter $\ell(\kappa){\ge}\text{min\_lvl}$; rank $(\ell(\kappa), |S_\kappa|, E(\kappa))$
        \FOR{\textbf{each} $\kappa \in K_t$}
            \IF{$\text{Verify}(\kappa, M, \Phi, S_\kappa, \text{forb})$ \COMMENT{STRIPS, $\Phi$, cycle, PresOut}} \label{ln:verify}
                \STATE $P \leftarrow \kappa.\text{patch}$; $(\mathcal{L}, \mathcal{I}) \leftarrow \text{PlanAnalysis}(P)$; $\text{vcnt}\leftarrow\{\}$; $\text{ok}\leftarrow\text{true}$; \textbf{break}
            \ENDIF
            \STATE append structured counterexample to $\text{v\_fb}$
        \ENDFOR
    \ENDFOR
    \STATE \textbf{if} $\neg\text{ok}$ \textbf{then return} \texttt{unknown\_safe\_stop}
\ENDWHILE
\RETURN \texttt{success} if $\text{Goal}(M)$ else \texttt{unknown\_safe\_stop}
\end{algorithmic}
\end{algorithm}

\subsection{Scoped Plan Repair and Verification}

Given the confirmed breakpoint, remaining suffix, local spatial context, and geometric feasibility constraints $\Phi$, the LLM proposes 1--3 structured recovery candidates. Constraining LLM proposals inside $S_\kappa$ lets natural-language multi-robot pipelines map continuous local geometry, including narrow bottlenecks, corridor yield pockets, and posture switches, into structured recovery intents while deterministic verification guards soundness. A symbolic classifier maps $(P, \kappa.\text{patch}, S_\kappa)$ to an objective level $\ell(\kappa) \in \{1,2,3,4\}$ rather than trusting self-reported labels. \textbf{L1 (Local)} inserts only a local action or posture tuck on the faulted robot without editing commitments. \textbf{L2 (Yield/Support)} inserts teammate yielding or support actions without editing external commitments. \textbf{L3 (Scoped Adjust)} modifies commitments inside $S_\kappa$, such as recalling R1 to reopen door B and deferring R1's office search, while preserving at least one external commitment. \textbf{L4 (Global Replan)} is authorized when $\text{fb}_{L4}$ triggers or when $S_{\text{joint}} = P$ spans the entire suffix, discarding the suffix with $S_\kappa = P$ to synthesize a fresh suffix from updated state $M$.

When a breakpoint cascades into multi-robot or multi-source collapse, local patching becomes counterproductive \citep{nebel1995planrepair}. Let $\mathcal{R}_{\text{aff}}$ be the set of distinct robots in $S_{\text{joint}}$. Whenever $|P| \ge 4$, multi-robot or multi-source collapse occurs with $|\mathcal{R}_{\text{aff}}| \ge 2$ or $|F_{\text{refuted}}| \ge 2$, and the impact ratio exceeds a threshold,
\begin{equation}
\frac{|S_{\text{joint}}|}{|P|} > \rho_{\text{escape}} \quad (\rho_{\text{escape}} = 0.65),
\end{equation}
ReScope-H skips L1--L3 search and triggers L4 global replanning directly. Otherwise, candidates meeting $\text{min\_lvl}$ are ranked lexicographically by $(\ell(\kappa),\ |S_\kappa|,\ E(\kappa))$, minimizing objective level $\ell(\kappa)$, closure size $|S_\kappa|$, and edit cost $E(\kappa)$, defined as total added, removed, or reordered commitments.

Before any patch commits, an independent symbolic verifier checks four properties. First, STRIPS progression evaluates unreached \texttt{unknown} fluents under optimistic prior determinization, which is re-verified online before execution. Second, projected $\Phi$ feasibility initializes $\rho_d$ from continuous grounded $\rho_d(t)$ in $M$, with symbolic door actions updating $\rho_d \in \{0,1\}$ and posture actions updating $q_i$. Third, the suffix must achieve $G$. Fourth, \texttt{PresOut} treats $P$ as its commitment set and verifies that every commitment in $P \setminus S_\kappa$ appears verbatim with identical skill, robot, and relative order in $\kappa.\text{patch}$. Unauthorized edits outside $S_\kappa$ in Eq.~\eqref{eq:skappa} fail \texttt{PresOut} unless L4 is authorized, while lexicographic ranking minimizes $|S_\kappa|$ to discourage gratuitous scope expansion. Rejected candidates produce structured counterexamples containing the violation cause, grounded robot rooms, closed doors, recent traces, and forbidden recovery actions, returned within $R_{\text{verify}} = 2$ retries. Three deterministic cycle checks prevent repetitive loops. The \textbf{no-redundant-observation check} rejects \texttt{observe} steps targeting already grounded conditions. The \textbf{no-repeat-failure check} forbids repeating an immediately failed recovery action without blocking nominal re-execution, resetting stagnation only after nominal progress. After two consecutive stalls on the same breakpoint or on \texttt{cross\_block} interference, it forces escalation to $\ell \ge 2$. The \textbf{geometric feasibility check} rejects passages violating $\Phi(r_i, q_i, d, t)$.

\textbf{Operational invariants.} In Algorithm~\ref{alg:hetcore}, each physical \texttt{observe} or action increments \texttt{steps} up to $T_{\max}$, each unknown precondition increments $\text{vcnt}$ up to $B_{\text{verify}} = 2$ per plan version, and at most $K_{\max}$ breakpoints trigger up to $R_{\text{verify}} = 2$ inner retries each. The loop therefore terminates in at most $T_{\max}$ steps and $K_{\max} \cdot R_{\text{verify}}$ repair queries without occlusion livelock. Every committed patch passes line~\ref{ln:verify} against $M$, ensuring soundness under optimistic prior determinization of unreached \texttt{unknown} fluents, the $\Phi$ proxy, and verbatim preservation outside $S_\kappa$ ($S_\kappa = P$ at L4).

\begin{table}[t]
\centering
\resizebox{\columnwidth}{!}{%
\begin{tabular}{lccccccl}
\toprule
 & \multicolumn{2}{c}{Tasks} & \multicolumn{3}{c}{Fault Type} & Doors & \\
\cmidrule(lr){2-3}\cmidrule(lr){4-6}
Scene & L2 & L3 & I & II & III & ($w_{\text{clear}}$) & Primary Challenge \\
\midrule
Residential & 18 & 12 & 8 & 11 & 11 & 3 (0.77--1.89m) & Narrow doors, 1-lane \\
Office & 20 & 6 & 9 & 9 & 8 & 4 (0.53--1.76m) & Misaligned 0.53m door \\
Grocery & 20 & 6 & 9 & 9 & 8 & 1 (1.81m) & Wide aisle, 6.4cm step \\
\midrule
\textbf{Total} & \textbf{58} & \textbf{24} & \textbf{26} & \textbf{29} & \textbf{27} & \textbf{8 doors} & \textbf{82 tasks, 902 eps} \\
\bottomrule
\end{tabular}}
\caption{Three-scene physical benchmark overview across Residential (\texttt{Beechwood}), Office (\texttt{office\_large}), and Grocery (\texttt{grocery\_store}).}
\label{tab:bench}
\end{table}

\begin{table*}[t]
\centering
\resizebox{\textwidth}{!}{%
\begin{tabular}{lcccccccccccc}
\toprule
 & \multicolumn{4}{c}{Level-2 SR (\%)} & L3 SR (\%) & \multicolumn{7}{c}{Overall (All 82 Tasks, 1 Run/Task)} \\
\cmidrule(lr){2-5}\cmidrule(lr){6-6}\cmidrule(lr){7-13}
Method & Beech. & Office & Groc. & Avg.$\uparrow$ & (24 Tasks)$\uparrow$ & SR (\%)$\uparrow$ & RC$\downarrow$ & LLM/ep$\downarrow$ & Time(s)$\downarrow$ & Viol.$\downarrow$ & V/100$\downarrow$ & $p$ \\
\midrule
SMART-LLM & 5.6 & 15.0 & 5.0 & 8.6 & 0.0 & 6.1 & --- & 3.0 & 19.9 & 1 & 0.40 & $<$0.0001$^{**}$ \\
PDDL-Replan & 27.8 & 60.0 & 25.0 & 37.9 & 16.7 & 31.7 & 11.37 & \textbf{1.0} & \textbf{104.8} & 47 & 4.35 & $<$0.0001$^{**}$ \\
EmboTeam & 16.7 & 45.0 & 35.0 & 32.8 & \textbf{37.5} & 34.1 & 7.95 & 7.1 & 105.9 & \textbf{9} & \textbf{0.88} & 0.0003$^{**}$ \\
COHERENT & 33.3 & 65.0 & 55.0 & 51.7 & 25.0 & 43.9 & 1.00$^\dagger$ & 43.5 & 214.4 & 57 & 3.19 & 0.0266$^*$ \\
ReAct & 33.3 & \textbf{75.0} & 60.0 & 56.9 & 33.3 & 50.0 & --- & 20.8 & 178.2 & 56 & 3.28 & 0.2101 \\
\midrule
\textbf{ReScope-H (Ours)} & \textbf{44.4} & \textbf{75.0} & \textbf{80.0} & \textbf{67.2} & 33.3 & \textbf{57.3} & \textbf{5.13} & 7.2 & 172.0 & 12 & 0.98 & --- \\
\bottomrule
\end{tabular}}
\caption{Main comparison across 6 planners (492 episodes; 902 across 11 modes in Tables~\ref{tab:master}--\ref{tab:ablation}, 1 run/task). V/100 is violations per 100 steps; Time(s) is mean latency. $p$: exact two-sided McNemar's test vs.\ ReScope-H on All-82 SR ($^*p{<}0.05$; $^{**}p{\le}0.0025$, 10-test Holm-Bonferroni; discordant pairs $(b,c)$: 44/2, 23/2, 23/4, 16/5, 11/5). `---': no multi-step repair; $^\dagger$single-action turns; bold RC/LLM/Time/Viol.\ compares closed-loop planners.}
\label{tab:master}
\end{table*}

\begin{figure*}[t]
\centering
\includegraphics[width=0.84\textwidth]{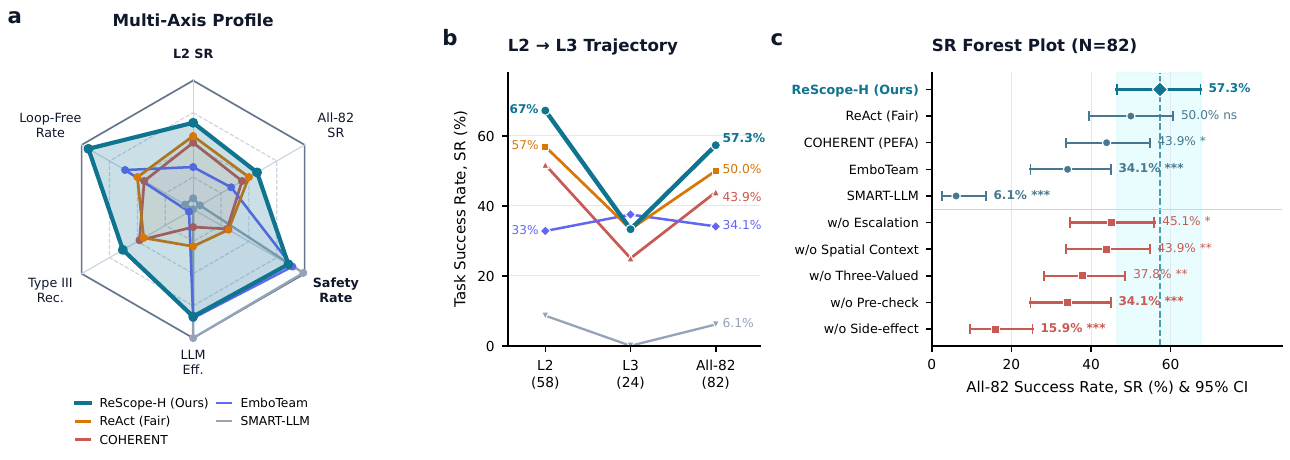}
\caption{(a) Six-axis normalized radar profile (L2 SR, All-82 SR, Safety Rate, LLM Efficiency, Type III Recovery, Loop-Free Rate) across five planners. (b) L2 $\rightarrow$ L3 $\rightarrow$ All-82 trajectory slopegraph. (c) All-82 SR forest plot with 95\% Wilson CIs and exact McNemar significance ($^*p{<}0.05$, $^{**}p{<}0.01$, $^{***}p{<}0.001$).}
\label{fig:pareto}
\end{figure*}

\section{Experiments}

We evaluate ReScope-H in closed-loop physical simulation across three buildings, comparing five baselines (Sec.~5.2), five module ablations (Sec.~5.3), and repair escalation and failure modes (Sec.~5.4).

\subsection{Experimental Setup}

All closed-loop experiments run in single-process \textbf{OmniGibson / Isaac Sim 5.1} with rigid-body collisions and articulated hinged doors across four platforms: \texttt{humanoid\_0}, \texttt{turtlebot\_0}, \texttt{drone\_detail\_0}, and \texttt{drone\_global\_0}. For low-level tractability, Level-3 manipulation uses \texttt{sticky\_assisted} grasping with a frozen \texttt{carry\_safe} posture, drop faults are scripted at transit waypoints, and drones follow kinematic waypoints. The benchmark spans three buildings and \textbf{82 long-horizon tasks} (Table~\ref{tab:bench}): 58 Level-2 single-breakpoint tasks across Fault Types I--III, plus 24 Level-3 compound multi-door and pick-and-place tasks. Following deterministic-decoding protocols for physics-based embodied benchmarks, each mode runs one rollout per task from fixed initial states, totaling 902 episodes across 11 modes under $T_{\max} = 20$ for Level-2, $24$ for Level-3, and $K_{\max} = 12$. Statistical uncertainty uses paired exact McNemar's tests and 95\% Wilson CIs. Each cross-scene task passes a clearance screen ($\text{EDT} \ge 0.32\,\text{m}$) measuring $w_{\text{clear}}(d)$ for $\Phi$.

All methods share \texttt{deepseek-v4-flash} at $\text{temperature} = 0$, plus identical skills, budgets, controllers, legality checks, and neutral sensor feedback. Five baselines are tested: \textbf{ReAct} \citep{yao2023react}, \textbf{COHERENT}, \textbf{EmboTeam} (PDDL-to-BT replanning), \textbf{SMART-LLM} (open-loop), and classical \textbf{PDDL-Replan} (deterministic weighted-A* STRIPS search with $h_{\text{add}}$ sharing ReScope-H's $\Phi$ and three-valued monitor at zero repair LLM calls). Five ablations isolate Algorithm~\ref{alg:hetcore} modules with $\Phi$ verification intact: \texttt{w/o Spatial Context} omits local geometry, \texttt{w/o Escalation} jumps to L4, \texttt{w/o Pre-check} skips \texttt{unknown} checks, \texttt{w/o Three-Valued} maps \texttt{unknown} to \texttt{broken}, and \texttt{w/o Side-effect} omits $\mathrm{Del}(\kappa)$.

We report task \textbf{Success Rate} (SR), \textbf{Average Repair Cost} (RC), \textbf{LLM Calls per Episode} (LLM/ep), mean wall-clock \textbf{Time(s)}, and \textbf{Physical Constraint Violations} as raw counts (Viol.) and rate per 100 executed actions (V/100). Here RC macro-averages commitments edited per repair across repaired episodes, LLM/ep counts initial synthesis, repair proposals, and verifier retries, and violations count simulator-logged tip-overs, unreached-goal claims, and doorway-reach or clearance breaches. Under these shared sensor-grounded conditions, ReScope-H's two-level local context extractor and $\Phi$ verification are architectural components isolated by our ablations. In Figure~\ref{fig:pareto}a, Safety Rate rescales V/100 to $[0,1]$, LLM Efficiency scales inversely with LLM/ep, and Loop-Free Rate is the share of episodes not exhausting $T_{\max}$. Paired significance uses exact two-sided McNemar's test at $p < 0.05$.

\subsection{Main Performance and Cross-Scene Generalization}

Table~\ref{tab:master} summarizes performance across all 58 Level-2, 24 Level-3, and 82 total tasks (902 episodes); Figure~\ref{fig:pareto} visualizes the LLM planner profiles and 95\% Wilson CIs.

\begin{table*}[t]
\centering
\resizebox{\textwidth}{!}{%
\begin{tabular}{lccccccccccccc}
\toprule
 & \multicolumn{7}{c}{Level-2 (58 Tasks)} & L3 (24) & \multicolumn{5}{c}{All-82 (82 Tasks)} \\
\cmidrule(lr){2-8}\cmidrule(lr){9-9}\cmidrule(lr){10-14}
Variant & SR (\%)$\uparrow$ & $\Delta$SR & I & II & III & RC$\downarrow$ & Viol.$\downarrow$ & SR (\%)$\uparrow$ & SR (\%)$\uparrow$ & RC$\downarrow$ & LLM/ep$\downarrow$ & Viol.$\downarrow$ & $p$ \\
\midrule
\textbf{ReScope-H (Full)} & \textbf{67.2} & --- & \textbf{14} & \textbf{11} & \textbf{14} & 4.75 & 7 & 33.3 & \textbf{57.3} & 5.13 & 7.2 & 12 & --- \\
\midrule
\texttt{w/o Spatial Context} & 53.4 & $-$13.8 & 14 & 7 & 10 & 4.00 & 19 & 20.8 & 43.9 & 4.42 & 8.0 & 26 & 0.0127$^*$ \\
\texttt{w/o Escalation} & 48.3$^*$ & $-$19.0 & 13 & 6 & 9 & 7.09 & 7 & \textbf{37.5} & 45.1 & 7.78 & 8.2 & 8 & 0.0414$^*$ \\
\texttt{w/o Pre-check} & 39.7$^*$ & $-$27.6 & 14 & 9 & 0 & 4.69 & 12 & 20.8 & 34.1 & 4.78 & 6.9 & 20 & 0.0005$^{**}$ \\
\texttt{w/o Three-Valued} & 39.7$^*$ & $-$27.6 & 14 & 9 & 0 & 5.00 & 7 & 33.3 & 37.8 & 4.56 & 6.4 & 13 & 0.0025$^{**}$ \\
\texttt{w/o Side-effect} & 22.4$^*$ & $-$44.8 & 6 & 0 & 7 & 3.78 & 6 & 0.0 & 15.9 & 4.16 & 4.9 & 7 & $<$0.0001$^{**}$ \\
\bottomrule
\end{tabular}}
\caption{Five-module ablation across Level-2 (58 tasks; I/II/III solved out of 20/20/18), Level-3 (24), and All-82 (82). Exact McNemar's test on raw SR ($^*p{<}0.05$; $^{**}p{\le}0.0025$, 10-test Holm-Bonferroni; L2 \texttt{w/o Spatial Context} $p{=}0.0574$); All-82 discordant pairs $(b,c)$: 14/3, 15/5, 24/5, 21/5, 35/1.}
\label{tab:ablation}
\end{table*}

\begin{figure*}[t]
\centering
\includegraphics[width=0.82\textwidth]{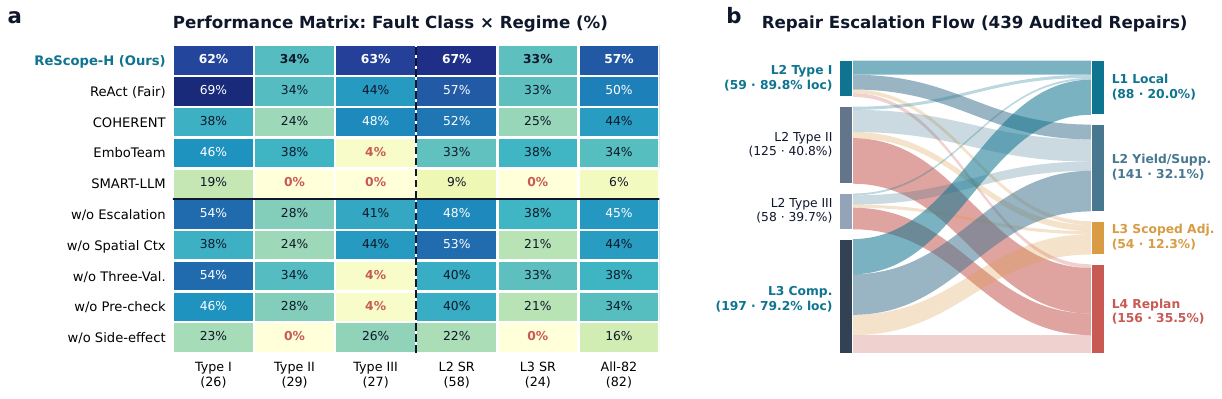}
\caption{(a) 10-LLM-mode $\times$ fault-class/regime performance matrix (\%), highlighting zero or near-zero failure regimes (0\%--4\%). (b) Curved alluvial flow of all 439 committed ReScope-H repairs into objective L1--L4 levels.}
\label{fig:anatomy}
\end{figure*}

\textbf{Overall performance.} ReScope-H leads at \textbf{67.2\%} Level-2 SR (first or tied-first in every building) and \textbf{57.3\%} All-82 SR (47/82 tasks), averaging \textbf{7.2 LLM calls/ep} (6.1 in Level-2, RC 4.75, 7 violations). Gains over ReAct are sharpest in Beechwood narrow doors (+11.1 pp) and Grocery aisles with 6.4\,cm step friction (+20.0 pp), while cutting All-82 raw violations by \textbf{4.7$\times$--4.8$\times$} against reactive baselines.

\textbf{Comparison with reactive planners.} ReAct trails by 7.3 pp at 50.0\% SR ($p = 0.2101$; Level-2 $p = 0.1796$). ReScope-H cuts LLM calls by \textbf{2.9$\times$} (7.2 vs.\ 20.8) and cuts violations by \textbf{4.7$\times$} raw and \textbf{3.3$\times$} step-normalized (0.98 vs.\ 3.28 per 100 steps); since wall-clock time is dominated by Isaac Sim physics stepping (14.9 vs.\ 20.8 steps), ReScope-H also finishes faster at 172.0\,s versus 178.2\,s. COHERENT drops 13.4 pp ($p = 0.0266^*$; Level-2 $p = 0.0490^*$) at \textbf{6.0$\times$} LLM calls (43.5/ep), 214.4\,s, and 3.19 V/100 due to repeated oracle-executor cycling.

\textbf{Comparison with classical, global, and open-loop planners.} Classical \texttt{PDDL-Replan} shares $\Phi$ and three-valued monitoring with zero repair LLM calls (1.0/ep, 104.8\,s), yet drops 25.6 pp to 31.7\% SR ($p < 0.0001^{**}$, 23/2) with 2.2$\times$ higher RC (11.37) and 4.4$\times$ higher V/100 (4.35), as continuous geometric deadlocks leave symbolic preconditions unchanged and trigger blocked-action retries. EmboTeam reaches 34.1\% SR ($p = 0.0003^{**}$) with 55.0\% higher RC and 0/18 Level-2 Type III recovery, edging ReScope-H by one residential Level-3 task (9 vs.\ 8/24) at 51.5\% higher RC (8.91 vs.\ 5.88). Open-loop SMART-LLM solves 6.1\% (0/24 Level-3).

\subsection{Five-Module Ablation Study}

Table~\ref{tab:ablation} isolates each ReScope-H module across 6 variants covering 348 Level-2 and 492 All-82 episodes. Removing any single module degrades All-82 SR at uncorrected $p < 0.05$, with 3 of 5 surviving 10-test Holm-Bonferroni correction, and each ablation collapses selectively on the fault class it guards.

\textbf{Fault-class attribution.} Removing symbolic side-effect closure, \texttt{w/o Side-effect}, cuts All-82 SR by 41.4 pp to 15.9\% ($p < 0.0001^{**}$), driving Level-2 Type II and Level-3 to \textbf{0/20} and \textbf{0/24} and Type I to 6/20. This shows that $\mathrm{Del}(\kappa)$ and \texttt{PresOut} act as a coupled pair: without $\mathrm{Del}(\kappa)$, $S_\kappa$ collapses to $S_{\text{joint}}$ and \texttt{PresOut} conservatively rejects patches touching downstream commitments, terminating all 69 failed runs early in \texttt{unknown\_safe\_stop} at 6.6 steps/episode. Its step-normalized violation rate of 1.29 per 100 steps exceeds ReScope-H's 0.98, confirming its lower raw count reflects early termination. Removing pre-execution checks or three-valued monitoring eliminates Level-2 Type III recovery at \textbf{0/18} ($p \le 0.0015^{**}$). Stale priors must therefore be actively grounded rather than executed blindly or misclassified as confirmed faults.

Removing \texttt{w/o Escalation} cuts Level-2 SR by 19.0 pp ($p = 0.0074^*$) and All-82 SR by 12.2 pp ($p = 0.0414^*$), inflating Level-2 RC by \textbf{+49.3\%} to 7.09 (7.78 overall) with 99 spurious repairs; it matches EmboTeam (37.5\%) on Level-3 at the cost of Level-2 locality. Removing \texttt{w/o Spatial Context} drops All-82 SR by 13.4 pp ($p = 0.0127^*$) and doubles violations (12 to 26). In an offline 200-trial unit test ($\text{seed} = 42$), direct VLM trust incurs 126/200 false acceptances (63.0\%) and 24/200 false failures (12.0\%), whereas \texttt{observation\_only} confirms 0/200 errors by construction.

\subsection{Repair Escalation and Failure Analysis}

Figure~\ref{fig:anatomy} maps the 10 LLM modes alongside all 439 committed ReScope-H repairs (242 Level-2, 197 Level-3; max 11/ep within $K_{\max} = 12$); in Level-2, primary breakpoints can trigger secondary physical retries resolved incrementally across 4.17 small patches/ep. Across 82 episodes, 594 total LLM calls (7.2/ep) reconcile exactly as 84 initial synthesis calls (2 retries), 439 committed proposals, and 71 verifier retries (1.16 calls/repair).

\textbf{Adaptive locality and replanning threshold.} Across all 82 tasks, \textbf{64.5\%} of repairs resolve locally within L1--L3 (Figure~\ref{fig:anatomy}b): \textbf{89.8\%} on Type I and \textbf{79.2\%} on compound Level-3 (100\% Office, 94.4\% Grocery), keeping Level-3 RC at 5.88 vs.\ 8.91 for EmboTeam. When Level-2 Type II or Type III faults cascade beyond $\rho_{\text{escape}} = 0.65$, 59.2\%--60.3\% of repairs route directly to L4.

\textbf{Failure anatomy and qualitative cases.} ReAct exhausts step budgets in 41/41 failed runs and COHERENT in 46/46, while SMART-LLM halts open-loop in 76/77. ReScope-H hits the step limit in only \textbf{5/35} failed runs, reaching a 93.9\% loop-free rate (Figure~\ref{fig:pareto}a). Three physical regimes ground these outcomes. On Office's misaligned 0.53\,m door, $\Phi$ blocks humanoid entry ($0.62 + 0.06 > 0.53\,\text{m}$) while permitting exterior door opening so \texttt{turtlebot\_0} searches the room. On Beechwood's 0.77\,m door ($7.5\,\text{cm}$ margin per side), L1 tucking and L2 yielding resolve corridor deadlocks, yet Beechwood Level-3 remains at 8.3\% (1/12) because lateral tracking drift occasionally exceeds $7.5\,\text{cm}$. On the 12 Office and Grocery Level-3 tasks, ReScope-H matches ReAct and EmboTeam at \textbf{58.3\%} (7/12), ahead of COHERENT (6/12) and SMART-LLM (0/12), at one-third ReAct's calls and lower RC than EmboTeam (5.88 vs.\ 8.91).

\section{Conclusion and Limitations}

We presented \textbf{ReScope-H}, a breakpoint-driven plan repair framework confining LLM patch synthesis inside deterministic symbolic boundaries. Continuous clearance anchors $\Phi$, two-level abstraction supplies local context on demand, and provenance-aware monitoring separates faults from unverified states, ensuring finite termination, optimistic soundness, and preservation outside $S_\kappa$ across 902 episodes.

\textbf{Limitations and future work.} Evaluation uses sequential $\text{head}(P)$ execution and greedy single rollouts ($\text{temperature}{=}0$), leaving ReAct's SR gap non-significant and Level-3 at 33.3\% vs.\ EmboTeam's 37.5\%. Experiments use one LLM, an accurate STRIPS model, \texttt{sticky\_assisted} grasping, and kinematic drones; multi-seed/LLM runs, concurrency, VLM noise, and hardware remain future work. See the appendix for full schemas, prompts, and extended results.

\bibliography{references}

\clearpage
\appendix

\section{STRIPS Action Schema and Platform Capabilities}

Table~\ref{tab:strips} summarizes the symbolic STRIPS action model shared by the initial PDDL planner, dependency analyzer $D_P$, and independent symbolic verifier. Platform capabilities $\mathrm{cap}(r_i)$ restrict legal actions: \texttt{humanoid\_0} executes ground transit, door opening, arm posture tucking, base recentering, room search, and manipulation; \texttt{turtlebot\_0} executes compact ground transit, corridor yielding, and low-clearance search; \texttt{drone\_detail\_0} and \texttt{drone\_global\_0} execute indoor and outdoor aerial surveys.

\begin{table*}[t]
\centering
\resizebox{\textwidth}{!}{%
\begin{tabular}{llll}
\toprule
Action Schema & Platforms & Key Preconditions $\mathrm{pre}(a)$ & Add / Delete Effects ($\mathrm{add}(a)$ / $\mathrm{del}(a)$) \\
\midrule
\texttt{move(r, u, v, d)} & All ground & $\texttt{at}(r,u)$, $\Phi(r,q_r,d,t)$, corridor free & $+\texttt{at}(r,v)$ / $-\texttt{at}(r,u)$ \\
\texttt{open\_door(r, d)} & \texttt{humanoid\_0} & $\texttt{at}(r,\mathrm{adj}(d))$, door sweep clear & $+\texttt{door\_open}(d)$ ($\rho_d \leftarrow 1$) / --- \\
\texttt{tuck\_arm(r)} & \texttt{humanoid\_0} & $\texttt{posture}(r) \neq \texttt{tucked}$ & $+\texttt{posture}(r,\texttt{tucked})$ ($w \leftarrow 0.62\,$m) / $-\texttt{wide\_posture}(r)$ \\
\texttt{nudge\_base(r, dir)} & Ground & Local clearance or sweep obstruction & $+\texttt{clearance\_ok}(r)$ or $+\texttt{sweep\_clear}(d)$ / --- \\
\texttt{yield\_corridor(r, v)} & Ground & $\texttt{at}(r,u)$, swap edge $(u,v)$ free & $+\texttt{at}(r,v)$, $+\texttt{corridor\_free}(u)$ / $-\texttt{at}(r,u)$ \\
\texttt{observe(r, $\alpha$)} & All & $\alpha \in \mathcal{L}$ with $\sigma(\alpha) = \texttt{unknown}$ & Grounds $\mathrm{src}(\alpha) \leftarrow \texttt{grounded}$ / --- \\
\texttt{search\_room(r, u)} & Ground / UAV & $\texttt{at}(r,u)$ (or aerial LOS for UAV) & $+\texttt{searched}(u)$ / --- \\
\texttt{pick\_object(r, o, u)} & \texttt{humanoid\_0} & $\texttt{at}(r,u)$, $\texttt{within\_reach}(r,o)$, $\texttt{hand\_free}(r)$ & $+\texttt{holding}(r,o)$ / $-\texttt{hand\_free}(r)$ \\
\texttt{place\_object(r, o, u)} & \texttt{humanoid\_0} & $\texttt{at}(r,u)$, $\texttt{holding}(r,o)$ & $+\texttt{placed}(o,u)$, $+\texttt{hand\_free}(r)$ / $-\texttt{holding}(r,o)$ \\
\bottomrule
\end{tabular}}
\caption{Summary of the STRIPS action model used for dependency graph analysis $D_P$, side-effect extraction $\mathrm{Del}(\kappa)$, and verifier progression.}
\label{tab:strips}
\end{table*}

\section{LLM Prompt Structure and Verifier Counterexamples}

When a breakpoint is confirmed, the repair proposer receives a structured JSON payload rather than raw scene geometry:
\begin{itemize}
    \item \textbf{Confirmed Breakpoint ($f_t$):} Failed action ID, robot ID, refuted preconditions $F_{\text{refuted}}$, failure reason (e.g., \texttt{door\_closed}, \texttt{clearance\_violation}, \texttt{path\_blocked\_by\_robot}, \texttt{object\_dropped}), and current grounded facts $M$.
    \item \textbf{Remaining Suffix ($P_t$) and Minimum Level ($\text{min\_lvl}$):} Ordered list of unexecuted commitments with action IDs, plus the deterministic escalation floor $\text{min\_lvl} \in \{1,2,4\}$ computed by Algorithm~1.
    \item \textbf{On-Demand Local Spatial Context (\texttt{LocalCtx}):} Measured doorway clear width $w_{\text{clear}}(d)$, current opening ratio $\rho_d(t)$, 2D EDT throat width, \texttt{single\_lane\_bottleneck} flag, teammate room occupancy, and adjacent \texttt{swap\_edges}.
    \item \textbf{Verifier Feedback (\texttt{v\_fb}) and Forbidden Actions (\texttt{forb}):} Structured counterexamples from rejected retries, listing the violated check (STRIPS precondition, $\Phi$ inequality, \texttt{PresOut} external commitment mismatch, or cycle rule), grounded robot rooms, closed doors, and forbidden immediately failed recovery actions.
\end{itemize}

The system prompt instructs the LLM to output 1--3 JSON recovery candidates ordered across intervention levels:
\begin{quote}
\small\ttfamily
You are the ReScope-H recovery proposer for a 4-robot heterogeneous team (humanoid\_0, turtlebot\_0, drone\_detail\_0, drone\_global\_0). Given a confirmed breakpoint, grounded facts, remaining plan suffix, and LocalCtx, propose 1--3 structured recovery patches: (L1) insert a single same-robot compensation (tuck\_arm, nudge\_base, or observe) keeping all remaining action IDs unchanged; (L2) insert bounded teammate yield or door-opening support without modifying external commitments; (L3) adjust commitments within the fault impact scope while preserving unaffected external commitments; (L4, only when min\_lvl=4) synthesize a new suffix from current grounded state.
\end{quote}

\section{Metric Definitions and Extended Results}

\subsection{Exact Definition of Average Repair Cost (RC)}

Let $\mathcal{E}_{\text{rep}} \subseteq \mathcal{E}$ be the subset of episodes in which at least one repair patch commits ($N_{\text{rep}}(e) \ge 1$). For episode $e \in \mathcal{E}_{\text{rep}}$, let $E(\kappa_i)$ be the number of added, removed, or reordered commitments in the $i$-th committed patch. We compute the per-episode mean repair cost $\overline{E}_e = \frac{1}{N_{\text{rep}}(e)} \sum_{i=1}^{N_{\text{rep}}(e)} E(\kappa_i)$ and report the unweighted macro-average across repaired episodes:
\begin{equation}
\text{RC} = \frac{1}{|\mathcal{E}_{\text{rep}}|} \sum_{e \in \mathcal{E}_{\text{rep}}} \overline{E}_e.
\end{equation}

\subsection{Extended Per-Scene Level-3 and All-82 Fault Breakdown}

Table~\ref{tab:ext_breakdown} complements Tables~2 and~3 of the main paper by detailing Level-3 solved counts per building (\texttt{Beechwood}: 12 tasks; \texttt{Office}: 6 tasks; \texttt{Grocery}: 6 tasks) alongside All-82 solved counts by fault class (Type~I: 26; Type~II: 29; Type~III: 27) across all 10 LLM modes (820 episodes; classical \texttt{PDDL-Replan} is detailed in Appendix~E, totaling 11 modes and 902 episodes).

\begin{table*}[t]
\centering
\resizebox{\textwidth}{!}{%
\begin{tabular}{lccccccc}
\toprule
 & \multicolumn{3}{c}{Level-3 Solved by Scene} & \multicolumn{3}{c}{All-82 Solved by Fault Type} & \\
\cmidrule(lr){2-4}\cmidrule(lr){5-7}
Mode (82 Tasks Each) & Beech. (/12) & Office (/6) & Groc. (/6) & Type I (/26) & Type II (/29) & Type III (/27) & All-82 SR (\%) \\
\midrule
SMART-LLM & 0 & 0 & 0 & 5 & 0 & 0 & 6.1 \\
EmboTeam & \textbf{2} & \textbf{3} & \textbf{4} & 14 & 13 & 1 & 34.1 \\
COHERENT & 0 & 2 & \textbf{4} & 14 & 9 & 13 & 43.9 \\
ReAct & 1 & \textbf{3} & \textbf{4} & \textbf{18} & 11 & 12 & 50.0 \\
\textbf{ReScope-H (Full)} & 1 & \textbf{3} & \textbf{4} & 16 & \textbf{14} & \textbf{17} & \textbf{57.3} \\
\midrule
\texttt{w/o Spatial Context} & 1 & 2 & 2 & 16 & 8 & 12 & 43.9 \\
\texttt{w/o Escalation} & \textbf{2} & \textbf{3} & \textbf{4} & 17 & 9 & 11 & 45.1 \\
\texttt{w/o Pre-check} & \textbf{2} & 2 & 1 & 17 & 10 & 1 & 34.1 \\
\texttt{w/o Three-Valued} & \textbf{2} & \textbf{3} & 3 & 19 & 11 & 1 & 37.8 \\
\texttt{w/o Side-effect} & 0 & 0 & 0 & 6 & 0 & 7 & 15.9 \\
\bottomrule
\end{tabular}}
\caption{Extended per-scene Level-3 solved counts and All-82 fault-class solved counts across all 10 LLM modes (820 episodes; see Table~\ref{tab:pddl_replan} for classical \texttt{PDDL-Replan}, 902 episodes total).}
\label{tab:ext_breakdown}
\end{table*}

\subsection{Failure-Mode Taxonomy}

Table~\ref{tab:failure_tax} summarizes why non-strict episodes terminate across all 10 LLM modes. ReAct and COHERENT exhaust the step budget in 41/41 and 46/46 failed episodes respectively, whereas ReScope-H hits the step limit in only 5/35 failed episodes, exiting cleanly via \texttt{unknown\_safe\_stop} when repair budgets exhaust or no verifiable patch exists.

\begin{table}[t]
\centering
\resizebox{\columnwidth}{!}{%
\begin{tabular}{lccccc}
\toprule
Mode & Max Rep. & Budget/Unmet & Unrecov. & Open-Loop & Phys. Viol. \\
\midrule
SMART-LLM & 0 & 0 & 1 & 76 & 1 \\
EmboTeam & 19 & 32 & 3 & 0 & 9 \\
COHERENT & 0 & 46 & 0 & 0 & 57 \\
ReAct & 0 & 41 & 0 & 0 & 56 \\
\textbf{ReScope-H (Full)} & 23 & \textbf{5} & 7 & 0 & 12 \\
\midrule
\texttt{w/o Spatial Context} & 30 & 6 & 10 & 0 & 26 \\
\texttt{w/o Escalation} & 20 & 13 & 12 & 0 & 8 \\
\texttt{w/o Pre-check} & 19 & 4 & 31 & 0 & 20 \\
\texttt{w/o Three-Valued} & 14 & 29 & 8 & 0 & 13 \\
\texttt{w/o Side-effect} & 5 & 31$^*$ & 33 & 0 & 7 \\
\bottomrule
\end{tabular}}
\caption{Failure-termination breakdown across the 10 LLM modes (820 episodes). Budget/Unmet combines step-budget exhaustions and empty-suffix unmet-goal halts; $^*$for \texttt{w/o Side-effect}, only 2/82 episodes reached $T_{\max} \ge 20$ while the remaining halts exited early in \texttt{unknown\_safe\_stop} (542 total executed steps, 6.61 steps/ep, 1.29 V/100).}
\label{tab:failure_tax}
\end{table}

\subsection{Logged Token Consumption Telemetry}

Token-usage counters (\texttt{prompt\_tokens}, \texttt{completion\_tokens}, aggregating initial synthesis and online calls) were enabled during the evaluation campaign for ReAct, SMART-LLM, \texttt{PDDL-Replan} (Appendix~E), and all five ReScope-H ablations; full ReScope-H, COHERENT, and EmboTeam runs completed prior to enabling token logging and are omitted rather than estimated. Table~\ref{tab:tokens} reports exact mean per-episode token counts for all instrumented LLM modes. Even under ablations that incur higher repair counts than full ReScope-H, total token usage stays $2.0\times$--$3.5\times$ below ReAct (57,526 tokens/ep).

\begin{table}[t]
\centering
\resizebox{\columnwidth}{!}{%
\begin{tabular}{lccc}
\toprule
Mode (82 Tasks) & Prompt Tok/ep & Comp. Tok/ep & Total Tok/ep \\
\midrule
ReAct & 54,354 & 3,172 & 57,526 \\
SMART-LLM & 1,098 & 243 & 1,341 \\
\texttt{w/o Spatial Context} & 21,770 & 7,654 & 29,423 \\
\texttt{w/o Pre-check} & 16,383 & 5,503 & 21,886 \\
\texttt{w/o Three-Valued} & 14,778 & 4,875 & 19,653 \\
\texttt{w/o Escalation} & 13,963 & 2,329 & 16,292 \\
\texttt{w/o Side-effect} & 4,579 & 512 & 5,091 \\
\bottomrule
\end{tabular}}
\caption{Exact logged mean token consumption per episode (including initial synthesis and online calls) across all token-instrumented LLM modes; full ReScope-H, COHERENT, and EmboTeam preceded token telemetry and are omitted.}
\label{tab:tokens}
\end{table}

\section{Controlled Offline VLM \texttt{observation\_only} Unit Test}

To verify the non-authoritative perception interface independently of closed-loop physics noise, we run a deterministic synthetic unit test ($N = 200$ trials, $\text{seed} = 42$) spanning four balanced regimes of 50 trials each:
\begin{enumerate}
    \item \textbf{Object Hallucination ($N=50$):} Simulated VLM outputs high-confidence positive object detection while grounded physical contact/pose sensors refute \texttt{holding} or target presence.
    \item \textbf{Door-Open Hallucination ($N=50$):} Simulated VLM reports a door as open while the grounded hinge joint angle $\rho_d(t)$ reports closed.
    \item \textbf{Occlusion / Missing Evidence ($N=50$):} Grounded physical evidence is missing or occluded while VLM emits noisy positive or negative guesses.
    \item \textbf{Dual-Source True Positive ($N=50$):} Both VLM candidate output and grounded physical sensors confirm the target predicate.
\end{enumerate}

Table~\ref{tab:vlm_audit} compares direct VLM acceptance against ReScope-H's \texttt{observation\_only} monitor (Eq.~4 of the main paper). Direct VLM trust yields 126/200 false acceptances (63.0\%) and 24/200 false broken verdicts (12.0\%), whereas \texttt{observation\_only} rejects all hallucinations and maps missing-evidence frames to \texttt{unknown} (0/200 errors by construction) while preserving 50/50 true-positive accuracy.

\begin{table}[t]
\centering
\resizebox{\columnwidth}{!}{%
\begin{tabular}{lcccc}
\toprule
Regime ($N=50$ each) & Direct Acc. & Direct FA / FB & \texttt{obs\_only} Acc. & \texttt{obs\_only} FA / FB \\
\midrule
Object Hallucination & 0.0\% & 100.0\% / 0.0\% & \textbf{100.0\%} & \textbf{0.0\% / 0.0\%} \\
Door-Open Hallucination & 0.0\% & 100.0\% / 0.0\% & \textbf{100.0\%} & \textbf{0.0\% / 0.0\%} \\
Occlusion / Missing & 0.0\% & 52.0\% / 48.0\% & \textbf{100.0\%} & \textbf{0.0\% / 0.0\%} \\
Dual-Source True Pos. & 100.0\% & 0.0\% / 0.0\% & \textbf{100.0\%} & \textbf{0.0\% / 0.0\%} \\
\midrule
\textbf{Total ($N=200$)} & 25.0\% & 63.0\% / 12.0\% & \textbf{100.0\%} & \textbf{0.0\% / 0.0\%} \\
\bottomrule
\end{tabular}}
\caption{Controlled offline VLM \texttt{observation\_only} unit test ($\text{seed}=42$, $N=200$). FA: false acceptance rate; FB: false broken rate.}
\label{tab:vlm_audit}
\end{table}

\section{Classical Deterministic Replanning Baseline (\texttt{PDDL-Replan})}

To test whether classical deterministic replanning can replace bounded LLM patch synthesis once breakpoints are grounded, we evaluate \texttt{PDDL-Replan} under the same initial plan synthesis, three-valued monitoring, bounded pre-checks, and $\Phi$ clearance constraints as ReScope-H across all 82 tasks (Table~\ref{tab:pddl_replan}). Although \texttt{PDDL-Replan} requires zero repair-time LLM calls, averaging 1.0 LLM/ep and 2,368 tokens/ep from initial synthesis alone, All-82 success drops by 25.6 percentage points to 31.7\%, solving 26/82 versus 47/82 tasks at exact two-sided McNemar $p < 0.0001$ with 23/2 discordant pairs. Full-suffix L4 rewrites raise average repair cost 2.2$\times$ from 5.13 to 11.37 and raise step-normalized violations 4.4$\times$ from 0.98 to 4.35 V/100.

On Level-2, sharing $\Phi$ and three-valued monitoring keeps violations low at 5 raw and 0.70 V/100, yet continuous geometric deadlocks such as \texttt{door\_sweep\_blocked}, \texttt{path\_blocked\_by\_robot}, and wall contacts are surfaced through \texttt{LocalCtx} rather than instantiated as dynamic preconditions in static STRIPS state $M$. Classical search therefore re-emits the blocked action until hitting $K_{\max}$, driving Grocery SR down to 25.0\% versus 80.0\%. On Level-3 compound manipulation tasks, repeated ungrounded \texttt{move\_to} and \texttt{grasp} retries push violations to 42 at 11.44 V/100 and drop SR to 16.7\%, with 0/6 in Office and 0/9 on Type III. Consequently, even though millisecond symbolic search lowers median episode latency to 25.7\,s compared with 129.7\,s for ReScope-H, heavy-tail geometric retry loops keep mean wall-clock time at 104.8\,s, peaking at 1,159.8\,s on \texttt{OFF-06}, 964.6\,s on \texttt{OFF-20}, and 528.9\,s on \texttt{L2-02}. These results confirm that bounded local spatial reasoning is indispensable alongside symbolic soundness.

\begin{table*}[t]
\centering
\resizebox{\textwidth}{!}{%
\begin{tabular}{lccccccccccccc}
\toprule
 & \multicolumn{4}{c}{Level-2 SR (\%)} & L3 SR (\%) & \multicolumn{8}{c}{Overall (All 82 Tasks, 1 Run/Task)} \\
\cmidrule(lr){2-5}\cmidrule(lr){6-6}\cmidrule(lr){7-14}
Method & Beech. & Office & Groc. & Avg.$\uparrow$ & (24 Tasks)$\uparrow$ & SR (\%)$\uparrow$ & Avg.\ RC$\downarrow$ & LLM/ep$\downarrow$ & Time(s)$\downarrow$ & Viol.$\downarrow$ & V/100$\downarrow$ & Token/ep$\downarrow$ & $p$ \\
\midrule
PDDL-Replan & 27.8 & 60.0 & 25.0 & 37.9 & 16.7 & 31.7 & 11.37 & \textbf{1.0} & \textbf{104.8} & 47 & 4.35 & 2,368 & $<$0.0001$^{**}$ \\
\textbf{ReScope-H (Full)} & \textbf{44.4} & \textbf{75.0} & \textbf{80.0} & \textbf{67.2} & \textbf{33.3} & \textbf{57.3} & \textbf{5.13} & 7.2 & 172.0 & \textbf{12} & \textbf{0.98} & N/L & --- \\
\bottomrule
\end{tabular}}
\caption{Comparison between classical deterministic symbolic replanning (\texttt{PDDL-Replan}) and \textbf{ReScope-H (Full)} across all 82 tasks (58 Level-2 with $T_{\max}=20$ and 24 Level-3 with $T_{\max}=24$; $K_{\max}=12$, 1 run/task). Both methods share identical initial NL-to-plan synthesis (\texttt{deepseek-v4-flash}, $\text{temperature}=0$), three-valued monitoring, bounded pre-checks, and platform-conditioned clearance grounding $\Phi$; upon confirmed breakpoints, \texttt{PDDL-Replan} invokes zero repair LLM calls and replans the full remaining suffix from grounded state $M$ via deterministic weighted-A* STRIPS search ($h_{\text{add}}$). Overall fault-class solved counts (Type I/II/III out of 26/29/27): \texttt{PDDL-Replan} 7/8/11 vs.\ ReScope-H 16/14/17 (Level-3: 2/2/0 vs.\ 2/3/3). $p$: exact two-sided McNemar's test on paired All-82 SR ($p = 0.000019$, discordant pairs $(b,c) = (23,2)$; Level-2 $p = 0.000076$, $(18,1)$; Level-3 $p = 0.2188$, $(5,1)$). ReScope-H token telemetry preceded instrumentation (N/L); \texttt{PDDL-Replan} averages 1,979 prompt and 389 completion tokens/ep from initial synthesis alone.}
\label{tab:pddl_replan}
\end{table*}

\section{Hyperparameter and Reproducibility Summary}

All 902 closed-loop episodes across 11 modes use \texttt{deepseek-v4-flash} at $\text{temperature} = 0$, $B_{\text{verify}} = 2$, $R_{\text{verify}} = 2$, $\rho_{\text{escape}} = 0.65$, $\delta_{\text{safe}} = 0.06\,\text{m}$, $K_{\max} = 12$, $T_{\max} = 20$ (Level-2) and $T_{\max} = 24$ (Level-3), and a pre-registered cross-scene clearance screen ($\text{EDT} \ge 0.32\,\text{m}$). All statistical comparisons apply exact two-sided McNemar's tests with 10-test Holm-Bonferroni correction across the 82 tasks.

\end{document}